\documentclass[letterpaper,10pt,conference]{ieeeconf}
\IEEEoverridecommandlockouts

\usepackage{mathptmx}
\usepackage{amsmath,amssymb,amsfonts}
\usepackage{mathtools}
\usepackage{dsfont}
\usepackage{siunitx}

\usepackage{graphicx}
\usepackage{epsfig}
\usepackage[usenames,dvipsnames,table,xcdraw]{xcolor}
\definecolor{green}{HTML}{5B996A}

\usepackage{array}
\usepackage{booktabs}
\usepackage[flushleft]{threeparttable}
\usepackage{arydshln}
\usepackage{makecell}

\usepackage{float}
\usepackage{algorithm}
\usepackage{algpseudocode}

\usepackage{caption}
\usepackage[caption=false,font=normalsize,labelfont=sf,textfont=sf]{subfig}
\usepackage{cuted}

\usepackage{multicol}
\usepackage{wrapfig}
\usepackage{titletoc}
\usepackage{xspace}
\usepackage{textcomp}
\usepackage{verbatim}
\usepackage{xurl}
\usepackage{etoc}
\usepackage[
    style=ieee,
    natbib=true,
    citestyle=numeric-comp,
    backend=biber,
    doi=false,
    isbn=false,
    url=false
]{biblatex}
\usepackage[bookmarks=true,hidelinks]{hyperref}
\usepackage{cleveref}

\begin{document}

\title{\LARGE\bfseries
UniKey: Keypoints as a Unified Interface\\
for Scalable Data Generation and Policy Learning
}


\author{
    Yuan Fang$^{1}$,
    Yixuan Wang$^{1}$,
    Peng-Hao Hsu$^{1}$,
    Richard Cheng$^{2}$,\\
    Changxi Zheng$^{1}$,
    Katherine Liu$^{2}$,
    and Yunzhu Li$^{1}$
    \thanks{$^{1}$Department of Computer Science,
    Columbia University, New York, NY, USA.}
    \thanks{$^{2}$Toyota Research Institute, USA.}
}

\maketitle
\thispagestyle{empty}
\pagestyle{empty}

\begin{strip}
    \centering
    \vspace{-30pt}
    \includegraphics[width=\linewidth]{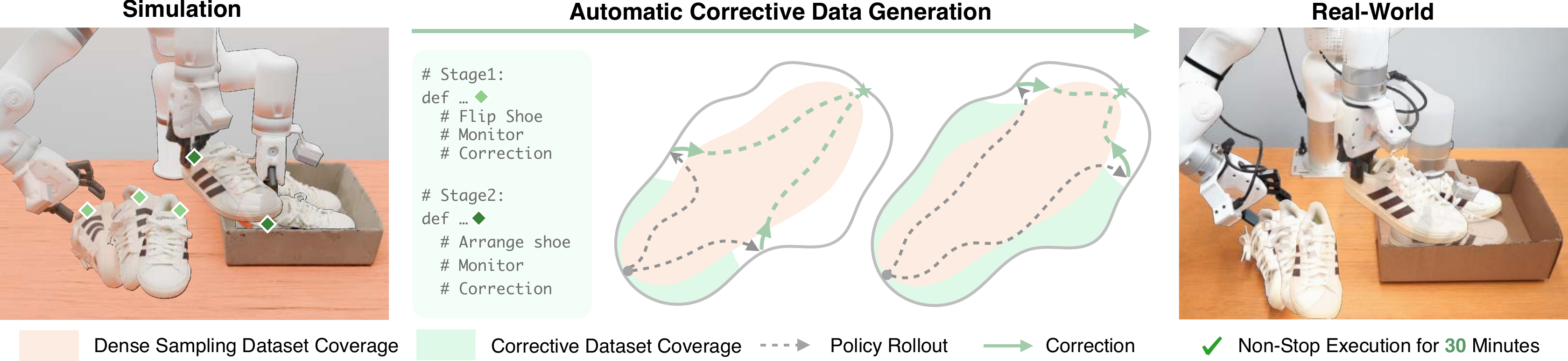}
    \vspace{-15pt}
    \captionof{figure}{%
        \textbf{ \textsc{UniKey}: Automatic Corrective Data Collection for Robust Imitation Learning}
 Achieving robust imitation learning policy in real world  typically requires humans to repeatedly evaluate policy and collect corrective data. Our framework automates this corrective data generation process by using keypoints as a unified interface for policy monitoring and motion planning. During simulated rollouts, keypoints are used to detect policy deviations and generate corrective data automatically. Policies are iteratively evaluated and fine-tuned using the collected corrective data. Trained entirely in simulation, policies achieve near-perfect success rates in real world.
    }
    \label{fig:teaser}
    \vspace{-5pt}
\end{strip}

        
\begin{abstract}
{I}{mitation} learning policies are prone to compounding errors during rollout. Improving robustness typically requires multiple iterations of policy evaluation and human corrective demonstrations around failure regions, which is costly and difficult to scale. In this work, we introduce \textsc{UniKey} that uses keypoints as a unified interface for policy monitoring and motion planning, which automates corrective data collection, enabling robust policy performance.
We formulate manipulation tasks as an optimization problem over relational keypoints. Additionally, we reuse the same set of keypoints to monitor task progress and detect policy deviations during rollout. 
Once a failure is detected, the motion planner takes over from the deviated state and generates corrective demonstrations, which are aggregated into the training dataset for policy finetuning. We evaluate our framework on three sim-to-real tasks and ten tasks from the RoboTwin benchmark. Compared with dense sampling, our approach achieves \textcolor{green}{2.65$\times$} higher data efficiency and \textcolor{green}{near-perfect} policy performance in both simulation and real world. Website: https://yfang777.github.io/UniKey\_Blog

\end{abstract}

\par\smallskip
{\small\noindent\textbf{Keywords: }Imitation learning, Failure Detection and Recovery, Manipulation Planning\par}

\section{Introduction}

Imitation learning policies \cite{zhao2023learning, chi2023diffusionpolicy, intelligence2025pi_} are susceptible to compounding errors: small deviations from expert behavior can lead to states poorly covered by the training data, where further errors become more likely and recovery becomes difficult. Improving robustness often involves repeatedly evaluating the policy and augmenting the training data with human-provided corrections \cite{ross2011reduction}. However, relying on humans to identify failures and demonstrate recovery behaviors makes this process costly and difficult to scale. Automating this corrective data collection loop is therefore an important step toward scalable robust manipulation policies.

We introduce \textsc{UniKey}, a framework that uses \textit{keypoints as a unified interface} to automatically (1) plan motion to solve the task, (2) monitor policy progress, and (3) generate corrective data.
Keypoints provide a unified geometric interface between low-level simulator states and high-level manipulation tasks, enabling both motion planning and policy monitoring. Our framework uses a vision-language-model agent to generate multi-stage keypoint programs. During policy execution, keypoint programs monitor policy task progress at the stage level and end-effector keypoint deviations at the step level. Once a failure is detected, the planner takes over from the failure state and automatically generates corrective motions. The resulting corrective data is aggregated into the training dataset, and the policy is finetuned on the dataset to improve robustness.

We identify \textit{divergence detection} as the key for corrective data generation. Our framework monitors policy failures at both the stage and step levels. First, it uses the keypoint constraints to evaluate the policy trajectory and identify the failed stage. Then, it compares the end-effector keypoint trajectory against the planner trajectory to locate the earliest divergent step. The simulator is then reset to the state at this step, and the planner takes over control to generate corrective motions. By identifying both the timestep at which divergence begins and what stage the planner should accomplish next, our framework enables automatic corrective data generation.

We compare our framework against dense sampling on three sim-to-real manipulation tasks and ten tasks from the RoboTwin2.0 benchmark \cite{chen2025robotwin} on three mainstream imitation-learning policies: ACT~\cite{zhao2023learning}, Diffusion Policy (DP)~\cite{chi2023diffusionpolicy}, and $\pi_{0.5}$~\cite{intelligence2025pi_}. Both approaches start from the same initial dataset and add an equal amount of data at each iteration, followed by policy fine-tuning and rollout evaluation. Across these tasks, our method achieves $2.65\times$ the data efficiency of dense sampling, and nearly perfect execution performance in the real world. Our website lists uncut videos of the policy continuously doing tasks for 30 minutes.
 
In summary, our contributions are threefold:
\begin{itemize}

\item We introduce a keypoint-program framework for expert and corrective data generation. By formulating manipulation tasks as keypoint-constrained optimization problems, our framework supports motion planning from both initial task states and policy failure states.

\item We develop an automatic divergence detection method that enables scalable and consistent evaluation of policy execution at both the stage and step levels, without relying on human judgment. It identifies the failed stage using keypoint constraints, then compares the end-effector keypoint trajectory with the planner reference to locate the earliest divergent step.

\item We evaluate our framework against dense sampling on three sim-to-real manipulation tasks and ten simulation tasks with three imitation-learning policies. Our framework achieves \textcolor{green}{$2.65\times$} the data efficiency of dense sampling and \textcolor{green}{nearly perfect} performance in real world.

\end{itemize}

\section{Related Work}

\subsection{Imitation Learning and Corrective Dataset Aggregation}

Imitation learning has been widely used for robot manipulation \cite{zhao2023learning, chi2023diffusionpolicy, black2024pi_0, intelligence2025pi, intelligence2025pi_, mercat2026vlafoundry}, but behavioral cloning is susceptible to compounding errors. DAgger addresses this issue by iteratively collecting expert labels on policy-induced states and aggregating them into the training set \cite{ross2011reduction}, which is costly and not scalable. Prior work tries to reduce the frequency of human-expert queries using safety classifiers \cite{zhang2017safedagger}, novelty estimation \cite{hoque2022thriftydagger}, and human judgment \cite{menda2019ensembledagger, kelly2019hg}. Intentionally inducing policy divergence offers another way to collect corrective data more efficiently \cite{zhang2024diffusion, jiang2025gsworld}. However, even with improved approaches, human effort still limits corrective data collection, so corrective data make up only a small portion of the dataset. Therefore, our work uses keypoints and simulation to automate policy divergence detection and corrective data generation, making on-policy corrective data the primary source of training data.

\subsection{Keypoint-Based Motion Planning and Policy Monitoring}

Keypoints provide a compact, object-centric representation for specifying manipulation objectives. kPAM first formulates category-level manipulation goals as geometric costs and constraints over semantic 3D keypoints \cite{manuelli2019kpam}. Recent advances in language models have enabled the generation of executable robot programs from natural-language instructions \cite{liang2023code}, making keypoints a useful interface for grounding these instructions. Prior work combines Segment Anything with vision-language models to identify consistent task-relevant keypoints across object instances \cite{fang2025kalm}, uses keypoint-based affordances to connect vision-language model predictions with robot actions \cite{liu2024moka}, and represents manipulation tasks as programmatic constraints over relational 3D keypoints \cite{huang2024rekep}. ReKep is particularly relevant to our work, as we build on its formulation of keypoint-constrained optimization for motion planning and use of agentic programming.

Beyond motion planning, keypoints also provide a geometric interface for reward design and policy monitoring. Prior work uses keypoint relations to define rewards for reinforcement learning in simulation \cite{narang2022factory, patel2025real} and utilizes visually tracked 2D keypoints for policy execution monitoring \cite{zhou2025code}. However, these methods need additional human design in keypoint programs and could not provide stage-wise failure localization for motion planning. Our framework reuses motion-planning constraints and monitors the policy based on ground-truth simulator keypoints. It then compares policy trajectories with planner references to locate divergent steps. The identified failure states and remaining stage constraints are then used to guide corrective planning, producing targeted demonstrations for iterative policy fine-tuning.

\subsection{Simulation for Data Generation and Policy Evaluation}

Prior work uses physics-based simulation \cite{todorov2012mujoco, nvidia2024isaacsim, Xiang_2020_SAPIEN, makoviychuk2021isaac} to scale robot demonstration collection by retargeting source trajectories, learning or optimizing expert behaviors, and synthesizing tasks and controllers with language or vision-language models \cite{mandlekar2023mimicgen,garrett2024skillmimicgen,jiang2025dexmimicgen,wang2024gensim,chen2025robotwin, hua2024gensim2}. Although these methods substantially broaden data coverage, their demonstrations are generally generated independently of failures encountered by the evolving policy. Simulation has also been used for policy evaluation \cite{zhang2025real,jain2025polarisscalablerealtosimevaluations,yu2025real2render2realscalingrobotdata}. However, these evaluation signals are typically used for benchmarking or assessing policy performance rather than to collect corrective demonstrations from the corresponding failure states.Our framework bridges data generation and policy evaluation in an iterative loop: keypoint programs generate the initial demonstrations, monitor policy rollouts, and localize divergence; detected failures then trigger targeted corrective data generation from the associated simulator states. 

After the policy achieves near-perfect performance in simulation, domain randomization is applied. Following prior work \cite{tobin2017domain, deshpande2026molmob0t, mercat2026vlafoundry, he2026viral, sadeghi2016cad2rl, akkaya2019solving, peng2018sim, andrychowicz2020learning}, we randomize camera extrinsics and intrinsics, object appearance, background color and lighting, and fine-tune the policy on the domain randomized data to enable zero-shot sim-to-real transfer.

\begin{figure*}[t]

    \centering
    \includegraphics[width=\linewidth]{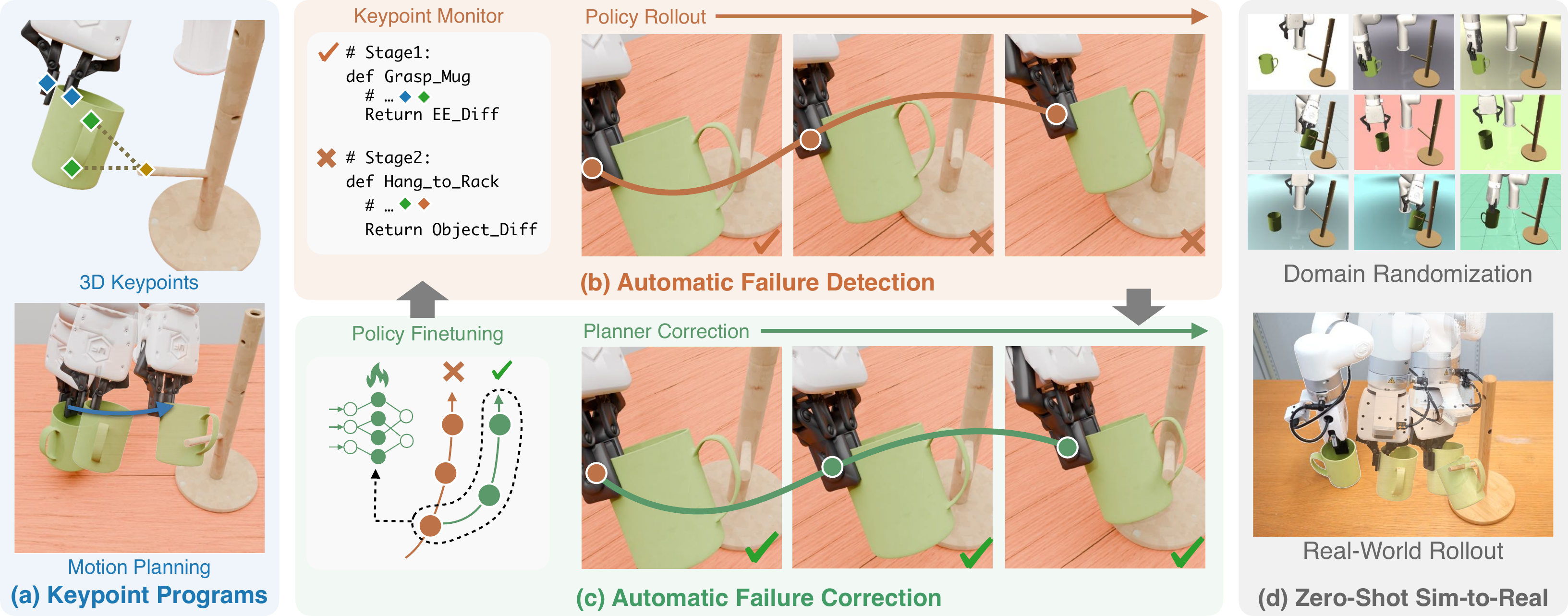}
    
    \caption{
    \small
    \textbf{\textsc{UniKey} Overview.}
    (a) A vision-language-model agent generates keypoint programs that enable motion planning based on object keypoints.
    (b) The imitation learning policy is monitored stage-wise using keypoint programs and step-wise using end-effector keypoint comparisons between the planner and the policy.
    (c) The planner takes over from the policy state at the detected divergence frame and generates corrective data for policy finetuning.
    The policy achieves near-perfect performance in simulation through iterations of (b) and (c).
    (d) The policy is finetuned on the domain-randomized dataset and achieves robust zero-shot performance in the real world.
    }

    \label{fig:method}
    \vspace{-5pt}
\end{figure*}
\section{Method}
As shown in Fig.~\ref{fig:method}, \textsc{UniKey} consists of four modules:
(a) keypoint programs,
(b) automatic failure detection,
(c) automatic failure correction, and
(d) zero-shot sim-to-real.
We describe each module in detail in the following subsections.

\subsection{Keypoint Programs}

\label{subsec:relational_keypoint} 

We represent the manipulation task as a constrained optimization problem of keypoints. Each keypoint is a 3D point attached to a rigid body, an articulated link, or a particle. Let $\mathbf{k}_i^t\in\mathbb{R}^{3}$ denote the 3D coordinates
of keypoint $i$ at timestep $t$, and let
$\mathbf{k}^t\in\mathbb{R}^{3N}$ denote the concatenated
coordinates of all $N$ keypoints. We decompose a task into $L$ stages. Each stage's objective is denoted as constraint functions: $F_{l}(\mathbf{k}) \leq \mathbf{0}$, , where $F_l: \mathbb{R}^{3N} \to \mathbb{R}^{m_l}$ is a vector-valued constraint function and $m_l$ is the number of constraints in stage $l$, for $l = 1,\ldots,L$

The optimization variable $T\in SE(3)$ is a relative rigid
transformation applied in the world frame, where
$R\in SO(3)$ and $\mathbf{p}\in\mathbb{R}^{3}$ denote its rotation
and translation, respectively.
Let $G$ denote the indices of keypoints currently
attached to the end effector or the grasped object.
The predicted keypoint coordinates are
\begin{equation}
\label{eq:keypoint_prediction}
\mathbf{k}_i^{t_{l+1}}
=
\begin{cases}
R\mathbf{k}_i^{t_l} + \mathbf{p},
& i\in G, \\[2pt]
\mathbf{k}_i^{t_l},
& \text{otherwise}.
\end{cases}
\end{equation}

The optimization problem is written as
\begin{equation}
\label{eq:keypoint_optimization}
\begin{aligned}
T^{*}
& =
\arg\min_{T}
||T T_{\mathrm{ee}}^{t_l}
-
T_{\mathrm{ee}}^{t_l}||_{F}^{2} \\
&\text{s.t.}\quad
F_{l+1}\left(\mathbf{k}^{t_{l+1}}\right)\leq 0 ,
\end{aligned}
\end{equation}
where $T_{\mathrm{ee}}^{t_l}$ is the end effector pose at the end timestep of stage $l$, $|\cdot|_{F}$ denotes the Frobenius norm. The optimized relative transformation $T^*$ yields the target
end-effector pose $T^*T_{\mathrm{ee}}^{t_l}$, satisfying the
stage constraints while remaining close to the current
end-effector pose.



We solve Eq. \ref{eq:keypoint_optimization} using dual annealing \cite{xiang1997generalized} with SLSQP \cite{kraft1988software} stage by stage, where the simulator states, image observations and planner actions are recorded $\tau_{\mathrm{planner}} = \{(s^t, o^t, a^t)\}_t$. For brevity, we denote planning from state $s^t$ through the remaining stages $l,\ldots,L$ as $\operatorname{Plan}(s^t, F_{l:L})$.


The planner can generate both \textit{complete} and
\textit{corrective} demonstrations using the same keypoint program.
To generate a complete demonstration, we sample an initial state
$s^0$ from the task initialization distribution and execute
the keypoint program from the first stage:
\begin{equation}
\tau^{\mathrm{complete}}
=
\operatorname{Plan}\left(s^0,F_{1:L}\right).
\end{equation}
Repeating this process produces the dense sampling demonstration dataset.

For corrective demonstration generation, the planner takes over from an intermediate state encountered during policy execution. Given a policy rollout state $s^t$ and its corresponding task stage $l_t$, we reset the simulator to $s^t$ and generate a corrective trajectory of $H$ steps:
\begin{equation}
\tau^{\mathrm{correction}}
=
\operatorname{Plan}\left(s^t, F_{l_t:L}, H\right).
\end{equation}
These corrective trajectories are added to the demonstration dataset, providing expert correction from policy-induced states.

\subsection{Automatic Failure Detection}
\label{subsec:policy_failure_monitor}

Although the programmatically generated dataset provides high-quality expert demonstrations, the learned policy \(\pi_{\theta}\) may encounter out-of-distribution states during closed-loop execution. We therefore evaluate the policy in simulation and reuse the relational keypoint program to automatically monitor each policy rollout.

The monitor operates at two levels. The stage-wise monitor evaluates the stage constraints to identify the stage at which the policy fails, while the step-wise monitor compares the policy trajectory with a planner-generated reference trajectory to identify the first timestep at which the deviation exceeds
a predefined threshold.

\subsubsection{Stage-Wise Monitor}

Consider a policy rollout
\[
    \hat{\tau}
    =
    ((\hat{s}^0, \hat{o}^0,\hat{a}^0),\ldots,(\hat{s}^{t_{\text{end}}}, \hat{o}^{t_{\text{end}}},\hat{a}^{t_{\text{end}}})).
\] We evaluate the stage-wise constraint functions on the keypoints embedded in simulator state
\(F_{1:L}\), introduced in
Sec.~\ref{subsec:relational_keypoint}, from \(t=0\) to the maximum task completion time \(t=t_{\text{end}}\). If a timestep at which the constraints are satisfied exists, we consider the rollout successful at stage \(l\) and continue to the next stage. Otherwise, the rollout is considered to have failed. The rollout is considered successful only if all stages are completed sequentially.

\subsubsection{Step-Wise Monitor}

Stage-Wise granularity alone is insufficient. Policy divergence does not always occur at the beginning of a stage and instead often occurs near its completion. For example, in the hang-mug task, the last stage is to hang the mug onto the rack. The policy is most likely to diverge from the planner when the mug is nearly placed onto the rack, rather than during the early-stage motion.

Given a policy rollout that fails at stage $l$, we locate the
divergence timestep within that stage using a planner-generated
reference trajectory. Let \(t_{\mathrm{start}}\) denote the end time of the last successful stage. We reset the simulator to the corresponding policy state \(\hat{s}^{t_{\mathrm{start}}}\) and execute the remaining motion planning from stage $l$ to generate a reference trajectory.

We compare the policy and planner end-effector trajectories using
three keypoints on the end effector. Let
$\mathbf{k}^{t}_{\mathrm{policy,EE}}\in\mathbb{R}^{9}$ and
$\mathbf{k}^{t}_{\mathrm{planner,EE}}\in\mathbb{R}^{9}$
denote their concatenated 3D coordinates at timestep $t$
along the policy and planner trajectories, respectively.
The deviation at timestep $t$ is defined as
\begin{equation}
d^t =
\left\|
\mathbf{k}^{t}_{\mathrm{policy,EE}}
-
\mathbf{k}^{t}_{\mathrm{planner,EE}}
\right\|_2.
\end{equation}
The divergence timestep $t_{\mathrm{div}}$ is the first timestep
within the failed stage at which $d^t$ exceeds the divergence
threshold $\delta$.
We record this timestep and its corresponding policy state
$\hat{s}^{t_{\mathrm{div}}}$ for corrective data generation.

\begin{algorithm}[t]
\caption{\textsc{UniKey} Training Procedure}
\label{alg:keypoint_corrective_learning}
\small
\begin{algorithmic}[1]
\Require Stage constraints $F_{1:L}$
\Require Divergence threshold $\delta$; corrective trajectory length $H$
\Require Aggregation rounds $J$; expert-data budget per round $B$
\State Generate initial dataset $\mathbf{D}_0$ using $F_{1:L}$
\State $\pi_{\theta_0} \gets \operatorname{Train}(\mathbf{D}_0)$
\For{$j=0,\ldots,J-1$}
    \State $\mathbf{C}_{j+1} \gets \emptyset$
    \While{$|\mathbf{C}_{j+1}| < B$}
        \State $\hat{\tau} \gets \operatorname{Rollout}(\pi_{\theta_j})$
        \If{$\hat{\tau}$ fails}
            \State $(t_{\mathrm{div}},l) \gets
                \operatorname{DetectDivergence}(\hat{\tau},F_{1:L},\delta)$
            \State $\tau^{\mathrm{correction}} \gets
                \operatorname{Plan}(\hat{s}^{t_{\mathrm{div}}},F_{l:L},H)$
            \State $\mathbf{C}_{j+1} \gets
                \mathbf{C}_{j+1} \cup \tau^{\mathrm{correction}}$
        \EndIf
    \EndWhile
    \State $\mathbf{D}_{j+1} \gets
        \mathbf{D}_j \cup \mathbf{C}_{j+1}$
    \State $\pi_{\theta_{j+1}} \gets
        \operatorname{Finetune}(\pi_{\theta_j},\mathbf{D}_{j+1})$
\EndFor
\State \Return $\operatorname{Finetune}
    (\pi_{\theta_J},\operatorname{Randomize}(\mathbf{D}_J))$
\end{algorithmic}
\end{algorithm}

\subsection{Automatic Failure Correction}
\label{subsec:planner_failure_correction}

Here, we utilize the  motion planning in Sec.~\ref{subsec:relational_keypoint} with the policy failure monitor in Sec.~\ref{subsec:policy_failure_monitor} to automatically construct corrective data. After the policy failure monitor identifies the earliest divergent step in the failed stage, we use the from-the-middle capability of the keypoint motion planner to correct the failure. Specifically, the simulator is reset to the recorded policy state \(\hat{s}^{t_{\mathrm{div}}}\), and the planner executes the remaining keypoint program from the failed stage: \( \tau^{\mathrm{correction}}
=
\operatorname{Plan}
\left(
\hat{s}^{t_{\mathrm{div}}},
F_{l_{t_{\mathrm{div}}}:L},
H
\right). \) The planner therefore takes over directly from the policy-induced OOD state and generates a corrective trajectory toward task completion.

\textbf{Corrective Data Length.}
For each detected failure, we use the planner to generate an $H$-step
corrective trajectory starting from the identified policy failure state.
The corrective horizon $H$ is a key hyperparameter that we study in
Sec.~\ref{subsec:ablation}. We repeat this process until a total of $B$
expert action steps are generated for the current aggregation round.

\textbf{Iterative Dataset Aggregation.}
Let $\mathbf{D}_j$ denote the aggregated dataset after iteration $j$.
At each iteration, we allocate a fixed expert-data budget of $B$
action steps. We repeatedly evaluate the current policy and generate
$H$-step corrective trajectories from detected failure states until
the per-round budget is reached. Let $\mathbf{C}_{j+1}$ denote the
set of corrective trajectories collected in iteration $j+1$, with
$|\mathbf{C}_{j+1}| = B$ expert action steps. The dataset is updated as
\begin{equation}
\mathbf{D}_{j+1}
=
\mathbf{D}_j
\cup
\mathbf{C}_{j+1}.
\end{equation}
Starting from the previous policy checkpoint $\pi_{\theta_j}$,
we finetune the policy on the complete aggregated dataset
$\mathbf{D}_{j+1}$ to obtain $\pi_{\theta_{j+1}}$. We
use all accumulated data to help prevent catastrophic forgetting.


\subsection{Zero-shot Sim-to-Real}
\label{subsec:zero_shot_sim_to_real}
After iterative corrective data generation and policy fine-tuning, we obtain a policy that achieves near-perfect performance in simulation. To reduce gaps in rendering, camera calibration, and physical dynamics, we augment the aggregated dataset by randomizing the visual domain, camera parameters, and physical dynamics in simulation. Domain randomization perturbs lighting, textures, object appearance, and backgrounds; camera randomization perturbs intrinsic and extrinsic parameters around the calibrated real-camera configuration; and dynamics randomization perturbs physical properties such as contact parameters, mass, friction, and damping. We then fine-tune the simulation policy on the augmented dataset and deploy it directly on the physical robot without real-world demonstrations or real-world policy fine-tuning, enabling zero-shot sim-to-real transfer.



We summarize the \textsc{UniKey} training procedure in Algorithm~\ref{alg:keypoint_corrective_learning}.
The policy is first trained on an initial dataset from dense sampling.
In each round, \textsc{UniKey} rollouts the policy and uses keypoints to automatically detect failed stage and divergence frame and generate corrective data. Then it aggregates the corrective data into the dataset and finetunes the policy.
Finally, the policy is finetuned on the augmented dataset for sim-to-real transfer.

\begin{figure*}[t]
    \vspace{-15pt}
    \centering
    \includegraphics[width=\linewidth]{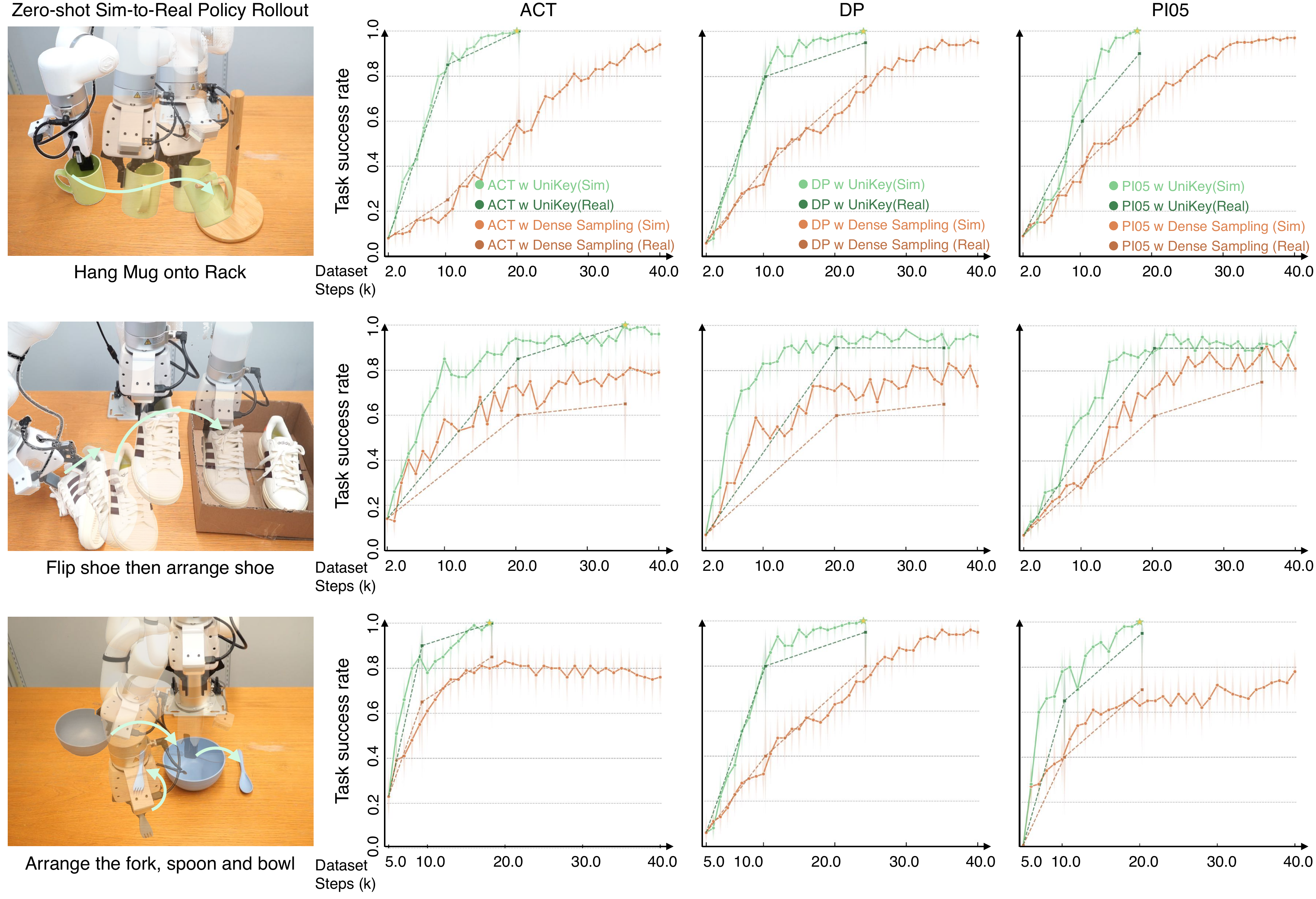}
    \caption{
    \small
    \textbf{Quantitative evaluation of sample efficiency and task success rates across tasks and policy architectures.} 
        Performance comparison between baseline dense sampling (brown) and \textsc{UniKey} (green) across three manipulation tasks (rows: mug hanging, shoe flipping and arranging and table arranging) and three policy architectures (cols: ACT \cite{zhao2023learning}, Diffusion Policy \cite{chi2023diffusionpolicy}, and $\pi_{0.5}$ \cite{intelligence2025pi_}). Both dense-sampling and \textsc{UniKey} initialize from identical base checkpoints trained on the same dense samplingdataset. At each new round, newly collected complete expert data (dense sampling ) / corrective data (\textsc{UniKey}) are aggregated into the datasets respectively and the previous round's checkpoint is finetuned on the whole new dataset. Our approach achieves significantly higher sample efficiency with nearly perfect performance in both simulation and the real world.
    }
    \vspace{-5pt}
    \label{fig:main_results}
\end{figure*}

\section{Experiments}

In this section, we study three questions:
(1) How does our method compare with baselines in terms of data efficiency and final success rate in simulation and the real world (Section~\ref{subsec:main_result})?
(2) What are the qualitative and quantitative characteristics of the collected corrective data (Section~\ref{subsec:corrective_analysis})?
(3) How does the performance of our framework vary with the corrective-data horizon and policy-divergence threshold (Section~\ref{subsec:ablation})?

\subsection{Experiment Setup}
\label{subsec:experiment_setup}

\paragraph{Task Setup} We evaluate our method on thirteen robotic manipulation tasks. Three tasks are instantiated in both mujoco simulation~\cite{todorov2012mujoco} and real world: (1) hang the mug onto the rack, (2) flip and then arrange the shoe, and (3) arrange the spoon, fork and bowl sequentially. The real-world embodiment is an xArm 7 robot arm (UFACTORY). We additionally evaluate our method on ten simulation tasks from the RoboTwin benchmark~\cite{chen2025robotwin}. For the three sim-to-real tasks, all training data are generated entirely in simulation while the resulting policies are evaluated in both simulation and the real world. 

\paragraph{Imitation-Learning Policies} Our contribution is a data-generation and aggregation strategy rather than a new policy architecture. We therefore evaluate our method with multiple visuomotor policies, including Action Chunking with Transformers (ACT)~\cite{zhao2023learning}, Diffusion Policy (DP)~\cite{chi2023diffusionpolicy}, and \(\pi_{0.5}\)~\cite{intelligence2025pi_}. For each policy architecture, our method and the dense-sampling baseline start from the same initial training dataset and checkpoint and add the same amount of new data in each round.

\paragraph{Evaluation Protocol} We measure the expert-data budget by the number of expert action steps stored in the training dataset and compare methods under matched cumulative budgets. Both methods start from the same initial dataset $\mathbf{D}_0$ and policy checkpoint. In each aggregation round, both methods receive the same additional
expert-data budget of $B$ action steps. Dense sampling allocates this budget to complete planner demonstrations, while \textsc{UniKey} allocates it to corrective data from policy-induced failure states. The newly collected data are aggregated with the existing dataset, and the previous checkpoint is fine-tuned on the updated dataset. We report task success rates over independently sampled evaluation scenes, using 100 rollouts in simulation and 20 rollouts in the real world.


\subsection{Data Efficiency and Final Success Rate}
\label{subsec:main_result}

\begin{table*}[t]
    \centering
    \caption{
    \textbf{Per-task success rates (\%) on 10 RoboTwin tasks.}
    Initial Success Rate denotes the success rate of the policy
    trained on the initial dataset.
    \textsc{UniKey} reports the best success rate achieved by our method.
    The numbers in parentheses below the \textsc{UniKey} success rates
    indicate the generated data budgets in steps.
    Dense Sampling is evaluated using the same data budget with \textsc{UniKey} for each task.  On the RoboTwin benchmark tasks \cite{chen2025robotwin}, \textsc{UniKey} achieves significantly higher success
rates than dense sampling.
    }

    \label{tab:robotwin_success}

    \setlength{\tabcolsep}{4.5pt}
    \renewcommand{\arraystretch}{1.15}

    \resizebox{\textwidth}{!}{%
    \begin{tabular}{lcccccccccc}
        \toprule
        \textbf{Method}
        & \makecell{\textbf{Adjust}\\\textbf{Bottle}}
        & \makecell{\textbf{Beat Block}\\\textbf{w/ Hammer}}
        & \makecell{\textbf{Rank Blocks}\\\textbf{by Color}}
        & \makecell{\textbf{Rank Blocks}\\\textbf{by Size}}
        & \makecell{\textbf{Click Alarm}\\\textbf{Clock}}
        & \makecell{\textbf{Click}\\\textbf{Bell}}
        & \makecell{\textbf{Dump Bin}\\\textbf{into Big Bin}}
        & \makecell{\textbf{Move Can}\\\textbf{to Pot}}
        & \makecell{\textbf{Move Playing}\\\textbf{Card Away}}
        & \makecell{\textbf{Move Stapler}\\\textbf{to Pad}} \\

        \midrule

        Initial Success Rate
        & 45 & 58 & 7 & 46 & 8
        & 16 & 70 & 25 & 18 & 0 \\

        \midrule

        Dense Sampling
        & 87 & 95 & 60 & 93 & 75
        & 81 & 87 & 87 & 72 & 39 \\

        \textsc{UniKey}
        & \textbf{100}
        & \textbf{100}
        & \textbf{91}
        & \textbf{100}
        & \textbf{100}
        & \textbf{100}
        & \textbf{100}
        & \textbf{100}
        & \textbf{100}
        & \textbf{91} \\

        & (5k)
        & (7k)
        & (20k)
        & (18k)
        & (15k)
        & (10k)
        & (3k)
        & (10k)
        & (9k)
        & (28k) \\

        \bottomrule
    \end{tabular}%
    }
\end{table*}
Figure~\ref{fig:main_results} compares our corrective-data method with dense sampling under matched cumulative data budgets. Across the evaluated tasks, policies trained with our method generally improve more rapidly as the dataset grows. In particular, our method concentrates supervision near states at which the current policy fails, whereas dense sampling continues to allocate data to both solved and unsolved portions of the task distribution. Consequently, the corrective-data strategy reaches high task success using fewer dataset steps. We quantify data efficiency by the dataset steps required to first reach 70\%, 80\%, and 90\% success, and report the average dense-to-\textsc{UniKey} data ratio across these thresholds, tasks, and policy architectures. By this measure, \textsc{UniKey} is $2.65\times$ more data-efficient than dense sampling. Furthermore, our method provides targeted corrective supervision at policy-induced states that are poorly covered by the training data, enabling higher final success rates.
The improvement is observed across ACT, Diffusion Policy, and $\pi_{0.5}$, indicating that the benefits of our data-collection strategy are consistent across the evaluated policy architectures. For the three sim-to-real tasks, these gains are also observed in the real world. This result suggests that the collected corrections address task-relevant failure modes rather than merely exploiting simulator-specific trajectories.

\subsection{Corrective Data Analysis}
\label{subsec:corrective_analysis}

\begin{figure}[t]
    \centering
    \includegraphics[width=\linewidth]{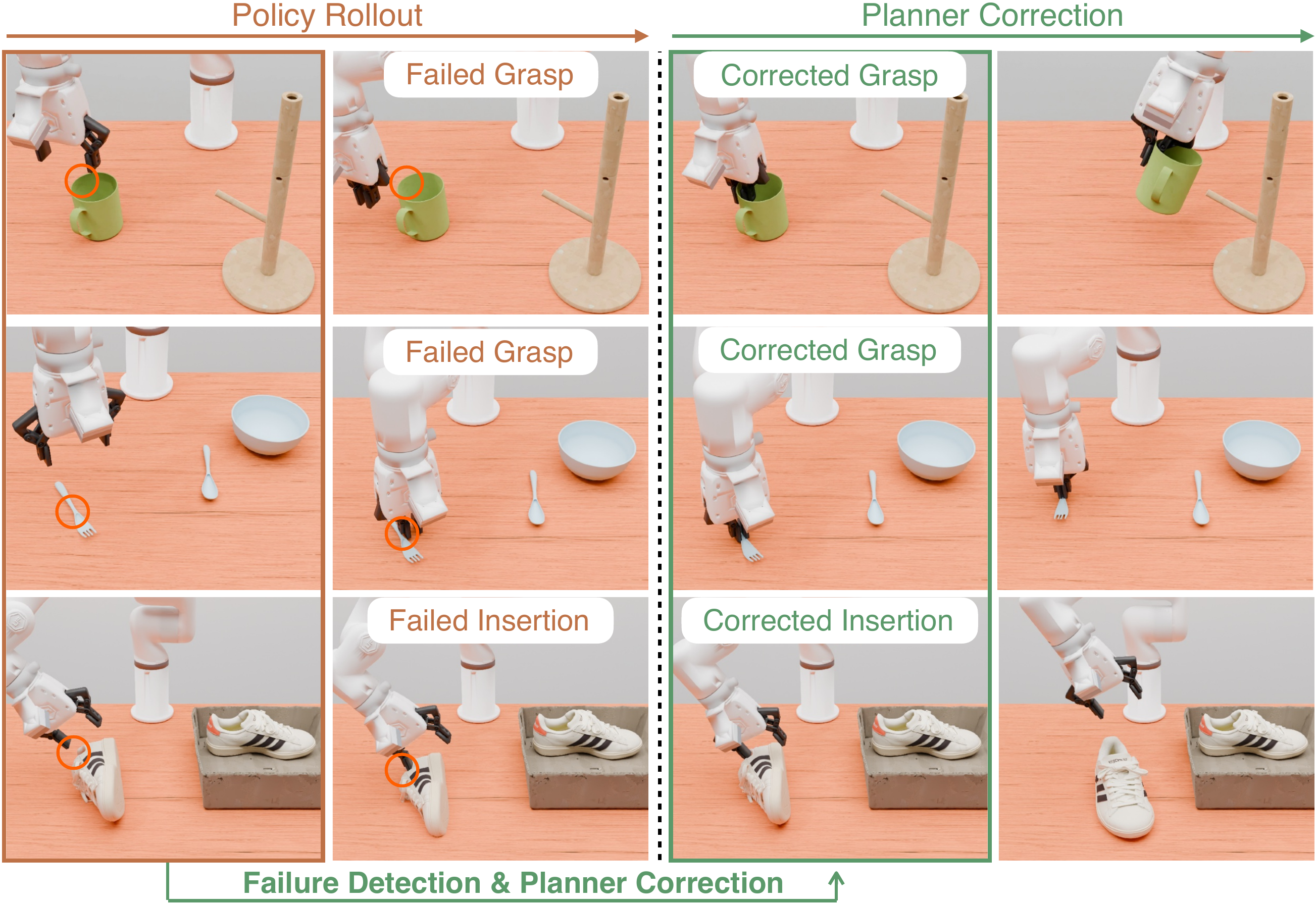}

    \caption{
\small
    \textbf{Qualitative examples of policy failures and planner corrections.}
    The left two columns show policy rollout failures monitored by keypoints.
    The right two columns show corrective motions generated by the keypoint planner.
    \textit{Top row:} The policy mis-predicts the mug rim position and fails to grasp the mug.
    \textit{Middle row:} The policy fails to grasp the fork due to the prediction error on the fork grasp point.
    \textit{Bottom row:} The policy fails to insert the gripper into the shoe due to insertion pose prediction error.
    In each row, \textsc{UniKey} successfully detects policy failed stage and frame and generates corresponding corrective data.
}
    \vspace{-10pt}
    \label{fig:qualitative_figure}
\end{figure}

\paragraph{Representative corrective demonstrations.}
Figure~\ref{fig:qualitative_figure} visualizes representative policy failures and the corresponding planner-generated corrections. Each row shows a nominal policy rollout up to a detected failure, followed by the corrective demonstration generated after restoring the
environment to a recoverable state.

\begin{figure}[t]
    \centering
    \includegraphics[width=\linewidth]{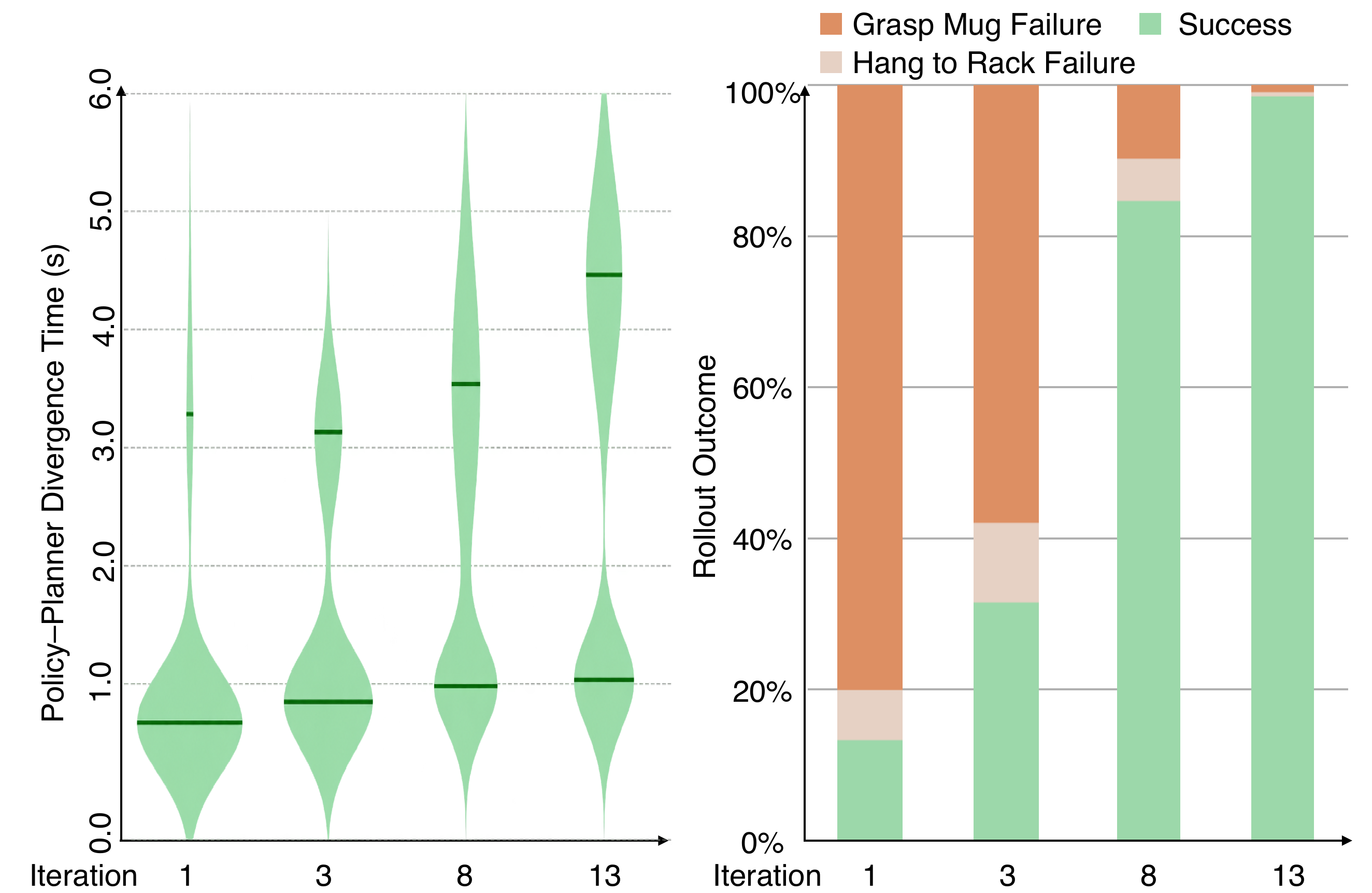}
\caption{
    \small
    \textbf{Left: Evolution of Divergence Time.}
    Distribution of the policy--planner divergence time across corrective-data aggregation iterations. As training progresses, the distribution, fitted with a two-component Gaussian mixture model (GMM, \(K=2\)), shifts toward later timesteps, indicating that the policy follows the expert planner trajectory for a longer duration before diverging.
    \textbf{Right: Evolution of Failure Modes.}
    Distribution of rollout outcomes across iterations. Early rollouts are dominated by grasp failures. As corrective data
    are iteratively aggregated, the success rate increases and both
    types of failure become rare.} 
    \label{fig:Evolution_of_policy_failurs}

    \vspace{-10pt}
\end{figure}
\paragraph{Evolution of Divergence TIme and Failure mode}

Figure~\ref{fig:Evolution_of_policy_failurs} examines how policy behavior evolves over successive corrective-data aggregation iterations. In the left panel, for each iteration, we fit a two-component Gaussian mixture model (GMM, \(K=2\)) to the policy--planner divergence times from 100 failed rollout samples. The earlier component mainly corresponds to divergence during
mug grasping, whereas the later component corresponds to divergence
during the rack-hanging interaction. As corrective data are iteratively aggregated, the distribution becomes increasingly weighted toward the later component. This indicates that the policy progressively learns to complete the earlier grasping motion and follows the planner for a longer duration before diverging during the more precise terminal interaction. The right panel further categorizes the rollout outcomes into grasp failure, rack-hanging failure, and success. In the early iterations, failures are dominated by unsuccessful grasps. After corrective demonstrations are collected from these states, grasp failures decrease substantially and the success rate increases. The overall failure rate decreases substantially over iterations,
with only a small fraction of rollouts failing in the final
iteration shown. Together, these results show that our method progressively resolves early failure modes and shifts the remaining policy errors toward later, more challenging portions of the task.

\subsection{Divergence Threshold and Corrective Horizons}
\label{subsec:ablation}

\begin{figure}[t]
    \centering
    \includegraphics[width=\linewidth]{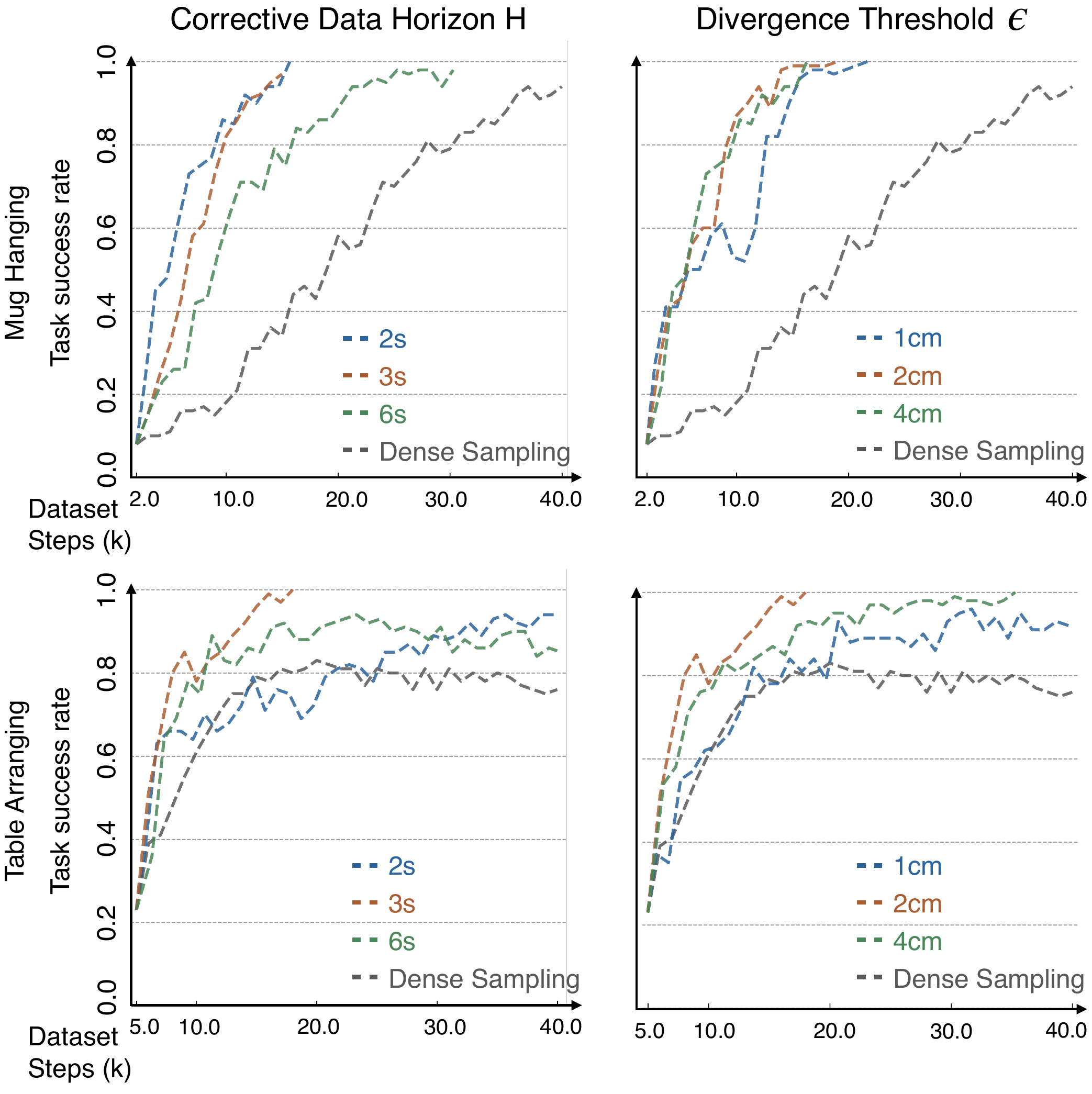}
\caption{
\small
\textbf{Study of the corrective horizon and divergence threshold.}
Task success rate as a function of cumulative dataset size
(in thousands of steps) on Mug Hanging (top) and Table Arranging (bottom).
Left: comparison of corrective horizons of 2, 3, and 6~s.
Right: comparison of divergence thresholds of 1, 2, and 4~cm.
Gray dashed curves represent the dense sampling baseline.
Empirically, we find that a 2~ / 3~s corrective horizon and a 2~cm
divergence threshold provide the best overall performance.
}
    \label{fig:ablation}
    \vspace{-5pt}
\end{figure}

Figure~\ref{fig:ablation} studies the sensitivity of \textsc{UniKey} to two key hyperparameters: the corrective horizon and divergence threshold. The corrective horizon determines the length of the planner-generated
corrective trajectory, while the divergence threshold controls how far the policy may deviate from the planner reference before a correction is generated. We vary each parameter independently while holding the other fixed.

Across both \textit{Mug Hanging} and \textit{Table Arranging}, corrective data consistently improve more rapidly than dense sampling over a broad range of settings. For \textit{Mug Hanging}, corrective horizons of 2--3\,s achieve similar rapid convergence, while a 6\,s horizon requires more data. For \textit{Table Arranging}, a 3\,s horizon yields the most stable improvement. This reflects a trade-off in correction length: overly short segments may not capture sufficient recovery behavior, whereas overly long segments spend additional data on portions of the trajectory that the policy can already execute.

A similar trade-off appears for the divergence threshold. A small threshold may generate corrections for benign deviations, resulting in redundant supervision, while a large threshold delays correction until the policy has deviated farther from the planner trajectory. Across both tasks, an intermediate threshold of 2\,cm provides consistently strong performance. Overall, the method remains effective across the tested settings, suggesting that its gains are not sensitive to a narrowly tuned hyperparameter configuration.

\section{Conclusion}

We presented \textsc{UniKey}, an automated framework that uses
keypoints as a unified interface for policy monitoring and motion
planning. By identifying failed stages and divergence timesteps,
the framework resets the simulator to the corresponding policy
states and generates targeted corrective demonstrations for
iterative dataset aggregation and policy finetuning.
Experiments on three sim-to-real manipulation tasks across three
policy architectures, together with evaluations on ten RoboTwin
tasks, demonstrate higher sample efficiency and task success rates
than dense sampling of complete expert trajectories.
Our analysis further shows that iterative correction reduces
early-stage failures and delays policy divergence.
Combined with simulation randomization, the learned policies
support zero-shot real-world deployment without real-world
demonstrations or policy finetuning.

\textbf{Limitations and Future Work.}
Our framework relies on a simulator that sufficiently captures
task-relevant geometry and dynamics, as well as rigid-body
assumptions in keypoint-based planning.
Future work could explore action-conditioned video models as
alternative simulators for corrective data generation.
Another direction is to use policies trained with model-free
reinforcement learning as alternative experts for generating
corrective demonstrations.

\section*{Acknowledgment}
This work was partially supported by the Toyota Research Institute.
We thank the members of the Robotic Perception, Interaction, and 
Learning Lab (RoboPIL) and our colleagues at the Toyota Research 
Institute for their insightful discussions and valuable feedback.

\printbibliography

\clearpage

\let\SavedAppendixScshape\scshape
\def\scshape{\Large\SavedAppendixScshape}
\appendix
\let\scshape\SavedAppendixScshape

\renewcommand{\thesubsubsection}
  {\thesubsection.\arabic{subsubsection}}
  
\begingroup

\etocstandardlines

\etocsettocstyle
  {\noindent{\large\bfseries Contents}\par\medskip}
  {}

\etocsetnexttocdepth{subsubsection}
\localtableofcontents

\endgroup

\subsection{Platform and Tasks}

\subsubsection{Robot Setup}
We use a tabletop-mounted UFactory xArm 7 robot equipped with a standard xArm gripper. Two Intel RealSense RGB-D cameras provide visual observations: a fixed D455 overlooking the workspace and a wrist-mounted D405 attached to link 7 via a custom 3D-printed bracket.

\subsubsection{Task Descriptions}
We evaluate our method on three manipulation tasks in both simulation and the real world. The task objectives and success criteria are defined as follows.

\textit{a) Hang Mug:}
The robot grasps a mug from the table and hangs it on a rack. The task requires precise alignment of the mug handle with the rack, particularly when the mug is grasped with an offset relative to the gripper. A rollout is successful if the mug remains securely hanging on the rack after the gripper releases it.

\textit{b) Arrange Table:}
The robot sequentially manipulates three objects (a spoon, a fork, and a bowl) to arrange them in designated positions on the table. A rollout is successful if all three objects are placed in their target positions.

\textit{c) Flip and Arrange Shoe:}
Starting with an upside-down shoe, the robot must flip it upright and place it within a designated region inside a shoe box. A rollout is successful if the shoe is upright and positioned within the target region.

\subsubsection{Object Initialization Range}
\begin{figure}[h]
    \centering
    \includegraphics[
        width=\columnwidth,
        keepaspectratio
    ]{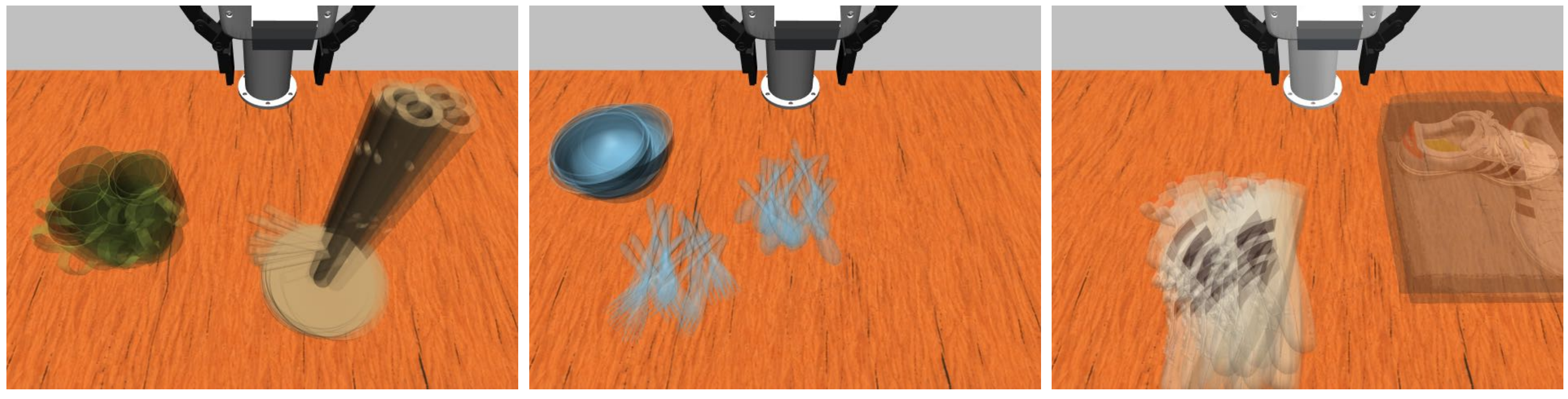}
    \caption{
    \textbf{Visualization of Initial Object Configurations.}
    Overlaid initial configurations for
    \textit{Hang Mug} (left),
    \textit{Arrange Table} (middle), and
    \textit{Flip and Arrange Shoe} (right).
    }
    \label{fig:initial_scene_overlay}
\end{figure}

For each task, we sample initial object configurations from
predefined task-specific ranges, as summarized in
Table~\ref{tab:initialization_ranges}.
Position and orientation variations are defined relative to
nominal object poses.
Fig.~\ref{fig:initial_scene_overlay} visualizes the sampled
initial configurations for all three tasks.
We use the same initialization distributions across all
compared methods to ensure a fair evaluation.

\begin{table}[h]
\centering
\footnotesize
\setlength{\tabcolsep}{4pt}
\caption{Object initialization ranges for the three tasks.}
\label{tab:initialization_ranges}
\begin{tabular}{@{}llccc@{}}
\toprule
Task & Object & $ x$ (cm) & $ y$ (cm) & $\theta$ (degree) \\
\midrule
Hang Mug
  & Mug  & $\pm 5$ & $\pm 5$ & $\pm 90$ \\
  & Rack & $\pm 1$ & $\pm 2$ & $\pm 32.5$ \\
\midrule
Arrange Table
  & Bowl  & $\pm 2.5$ & $\pm 2.5$ & $0$ \\
  & Fork  & $\pm 5$ & $\pm 5$ & $\pm 45$ \\
  & Spoon & $\pm 5$ & $\pm 5$ & $\pm 45$ \\
\midrule
Flip Shoe
  & Right shoe & $\pm 2.5$ & $\pm 5$ & $\pm 22.5$ \\
  & Tray       & $0$ & $0$ & $\{-45,45\}$ \\
\bottomrule
\end{tabular}

\vspace{2pt}
\begin{minipage}{\columnwidth}
\scriptsize
\textit{Note:} Continuous offsets are sampled uniformly.
The two tray orientations are sampled with equal probability,
and the left shoe remains aligned with the tray.
\end{minipage}
\end{table}

\subsection{Datasets}

\subsubsection{Iterative Dataset Aggregation}
For each task, we initialize policy training with a small set of expert demonstrations generated in simulation. Both UniKey and dense sampling use the same initial dataset and policy checkpoint to ensure a fair comparison.

We iteratively expand the training dataset using two strategies. UniKey generates corrective trajectories when policy divergence is detected, while dense sampling collects complete expert demonstrations. After each data collection round, the newly generated trajectories are added to the training dataset for policy fine-tuning. We compare the two methods at matched cumulative dataset sizes, measured by the total number of action steps.

\subsubsection{Domain Randomization}
To enable sim-to-real transfer, we apply domain randomization
to the simulation data, including variations in object appearance,
background colors and textures, camera configurations, and lighting
conditions. Specifically, we use MuJoCo's native OpenGL renderer for visualization and randomize object and background colors
through hue, saturation, and brightness adjustments, perturb camera
extrinsics and focal lengths, and vary the number, positions, and
intensities of light sources. Appearance and lighting parameters
are shared across camera views, while camera perturbations are
sampled independently.

\begin{figure*}[t]
    \centering
    \includegraphics[
        width=0.9\textwidth,
        height=0.9\textheight,
        keepaspectratio
    ]{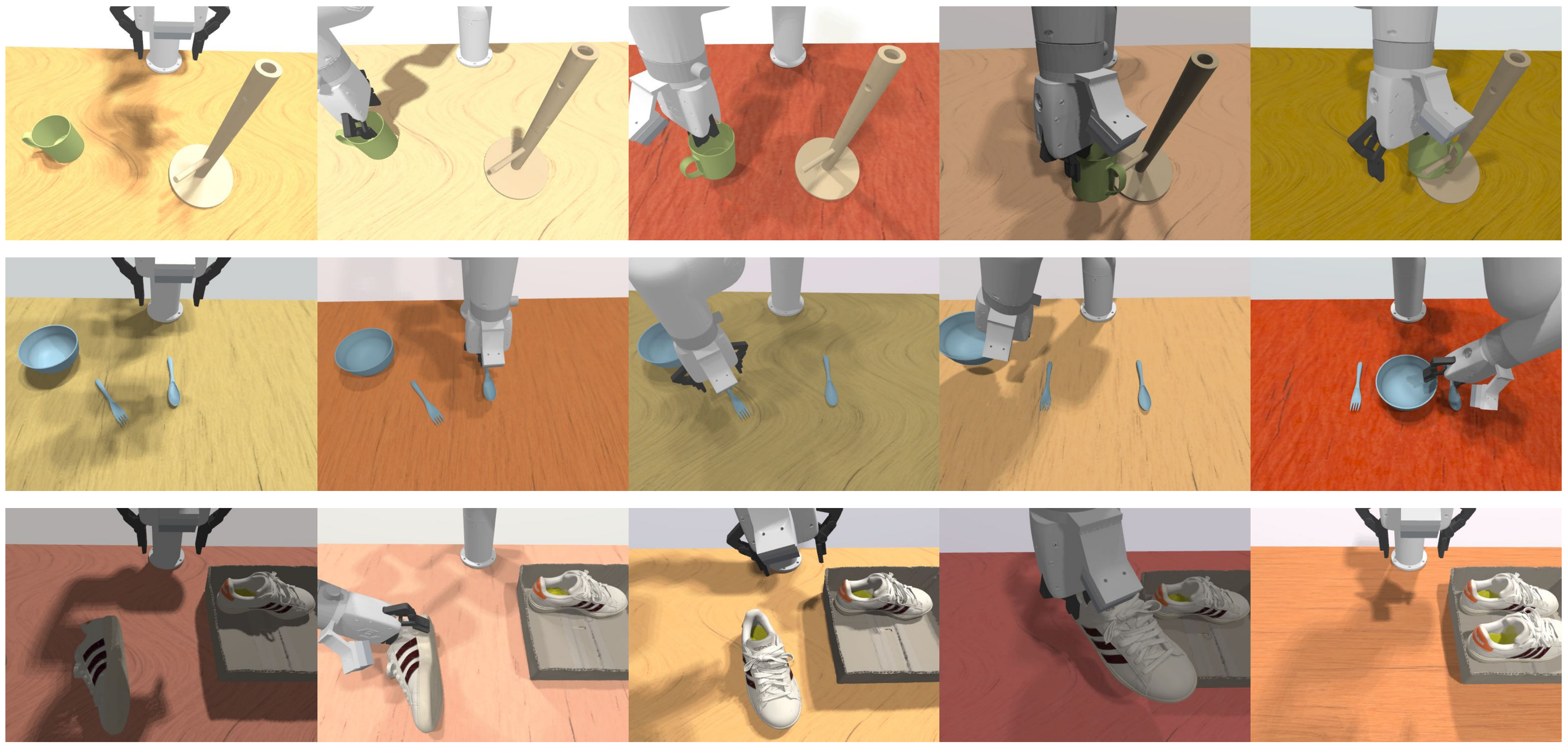}
    \caption{
    \textbf{Visual Domain Randomization.}
    Representative examples of randomized simulation environments
    across the three manipulation tasks.
    We randomize object appearance, background colors and textures,
    camera parameters, and lighting conditions to increase visual
    diversity and facilitate sim-to-real transfer.
    Object geometry and collision properties remain unchanged.
    }
    \label{fig:domain_randomization}
\end{figure*}

The randomization parameters and their sampling ranges are
summarized in Table~\ref{tab:domain_randomization}.
Representative randomized scenes are shown in
Fig.~\ref{fig:domain_randomization}.
We fine-tune the policies on randomized simulation data before
deploying them in the real world, without collecting real-world
demonstrations or performing real-world fine-tuning.

\begin{table*}[t]
\centering
\small
\setlength{\tabcolsep}{6pt}
\caption{Domain randomization configuration shared across all three tasks.
Parameters are sampled once per episode.}
\label{tab:domain_randomization}

\begin{tabular*}{0.9\textwidth}{@{\extracolsep{\fill}}lll@{}}
\toprule
Component & Parameter & Range / Value \\
\midrule
D455 Camera
  & Translation, each axis (cm) & $\pm 0.5$ \\
  & Rotation, each axis ($^\circ$) & $\pm 1.0$ \\
  & Focal-length multiplier & $[0.99,\,1.01]$ \\
\midrule
D405 Camera
  & Translation, each axis (cm) & $\pm 0.2$ \\
  & Rotation, each axis ($^\circ$) & $\pm 0.5$ \\
  & Focal-length multiplier & $[0.99,\,1.01]$ \\
\midrule
Table and Floor
  & Hue shift ($^\circ$) & $\pm 20$ \\
  & Saturation multiplier & $[0.7,\,1.3]$ \\
  & Brightness multiplier & $[0.7,\,1.3]$ \\
\midrule
Object Appearance
  & Hue shift ($^\circ$) & $\pm 50$ \\
  & Saturation multiplier & $[0.7,\,1.3]$ \\
  & Brightness multiplier & $[0.7,\,1.3]$ \\
\midrule
Lighting
  & Number of lights & $\{1,\,2,\,3,\,4\}$ \\
  & Total brightness & $[0.4,\,1.8]$ \\
  & Diffuse share & $[0.55,\,0.95]$ \\
  & Light position $x$ (m) & $[-1.5,\,1.5]$ \\
  & Light position $y$ (m) & $[-1.5,\,1.5]$ \\
  & Light position $z$ (m) & $[1.5,\,4.0]$ \\
\bottomrule
\end{tabular*}

\vspace{3pt}
\begin{minipage}{0.9\textwidth}
\footnotesize
\textit{Note:}
Hue shifts are relative to the original appearance, while
saturation and brightness are multiplicative factors.
Hue values wrap periodically, and saturation and brightness
are clamped to $[0,1]$.
\end{minipage}
\end{table*}

\subsection{Policy Training}

\subsubsection{Observations and Actions}
We collect RGB observations from two cameras at 30 Hz,
while the policies operate at 10 Hz. At each policy step,
the policy takes the latest available camera observations
and the current robot proprioceptive state as input and
predicts a sequence of future target end-effector states
as actions. Both the proprioceptive state and each predicted
action are represented as 10-dimensional vectors comprising
a 3D position, a 6D rotation representation, and a scalar
gripper state.

\subsubsection{Policy Architectures}
We evaluate three imitation learning architectures:
Action Chunking Transformer (ACT), Diffusion Policy (DP),
and $\pi_{0.5}$. We use the LeRobot~\cite{cadene2024lerobot}
implementations for ACT and DP, and the
OpenPI~\cite{openpi2025} implementation for $\pi_{0.5}$.
We configure all three architectures to use the same
observation and action interfaces, with architecture-specific
normalization settings. This allows us to evaluate the
effectiveness of automatic corrective data generation
across different policy architectures.

\subsubsection{Training Settings}
All policies receive two RGB camera views at a resolution
of $224 \times 224$ and predict action sequences with
a horizon of 16 steps. During deployment, the policies
operate at 10 Hz, while low-level robot control runs
at 50 Hz. We execute one policy interval before replanning,
corresponding to five low-level control updates.
We configure the input and output dimensions, normalization
schemes, and action horizons for each implementation
as summarized in Table~\ref{tab:policy_settings}.
For each architecture, UniKey and dense sampling use
identical training configurations and differ only in
their data generation strategies.

\begin{table}[h]
\centering
\footnotesize
\setlength{\tabcolsep}{3pt}
\renewcommand{\arraystretch}{1.1}

\caption{\textbf{Policy training and execution settings.}
MM denotes min--max normalization, while MM$_{\mathrm{xyz}}$
normalizes only the three position channels.
All policies use absolute actions.}

\label{tab:policy_settings}

\begin{tabular*}{\columnwidth}
{@{\extracolsep{\fill}}lccc@{}}
\toprule
\textbf{Setting} & \textbf{ACT} & \textbf{DP}
                & $\boldsymbol{\pi}_{0.5}$ \\
\midrule
Implementation & LeRobot & LeRobot & OpenPI \\
\midrule
Visual normalization & MM & MM & Identity$^\dagger$ \\
State normalization  & MM & MM & MM \\
Action normalization & MM
                     & MM & MM \\
Relative actions     & No & No & No \\
\midrule
Image resolution     & $224{\times}224$
                     & $224{\times}224$ & $224{\times}224$ \\
Camera views         & 2 & 2 & 2 \\
State dimension      & 10 & 10 & 10 \\
Action dimension     & 10 & 10 & 10 \\
Observation steps    & 1 & 1 & 1 \\
\midrule
Prediction horizon $T_{\mathrm p}$ & 16 & 16 & 16 \\
Execution horizon $T_{\mathrm e}$  & 1 & 1 & 1 \\
Policy frequency (Hz)             & 10 & 10 & 10 \\
Action ensembling coefficient     & 0.02 & 0.02 & 0.02 \\
Low-level Control frequency (Hz)  & 1000 & 1000 & 1000 \\
\bottomrule
\end{tabular*}

\vspace{3pt}
\begin{minipage}{\columnwidth}
\scriptsize
\textit{Note:}
State and action vectors contain position (3),
rotation (6), and gripper state (1).
$\pi_{0.5}$ internally pads these vectors to
32 dimensions.
$T_{\mathrm p}$ denotes the prediction horizon at 10 Hz,
while $T_{\mathrm e}$ denotes the number of policy
intervals executed before replanning.
Each policy interval corresponds to five control
updates at 50 Hz.
$^\dagger$Identity denotes dataset-level normalization;
OpenPI performs internal image preprocessing.
\end{minipage}
\end{table}

\subsection{Policy Evaluation}

\subsubsection{Evaluation Protocol}
We evaluate policy performance in both simulation and the real world. For each task, initial object configurations are sampled from predefined ranges to assess robustness to variations in object placement.

For each policy checkpoint, we conduct 100 rollouts in simulation and 20 rollouts in the real world. We report the success rate, defined as the fraction of rollouts that successfully complete the task.

During real-world deployment, the policy operates at 10 Hz using a non-blocking control pipeline. RGB observations are collected at 50 Hz, and the policy uses the most recent available observations at each control step. Sensor acquisition, policy inference, and robot control are executed asynchronously to reduce control latency.

\subsubsection{Initial Scene Overlay.}
We first mount the external camera in a fixed position and
estimate its extrinsic parameters using a calibration board.
We use these parameters to configure the simulated camera
pose and train policies in simulation. During real-world
evaluation, we overlay the simulated initial scene onto the
real camera image and adjust the physical objects to match
their simulated placements. We use the same reference
configurations across policy checkpoints to ensure consistent
initial conditions for real-world comparisons.

\subsubsection{Sim-to-Real Comparison.}
\begin{figure*}[t]
    \centering
    \includegraphics[
        width=\textwidth,
        height=0.95\textheight,
        keepaspectratio
    ]{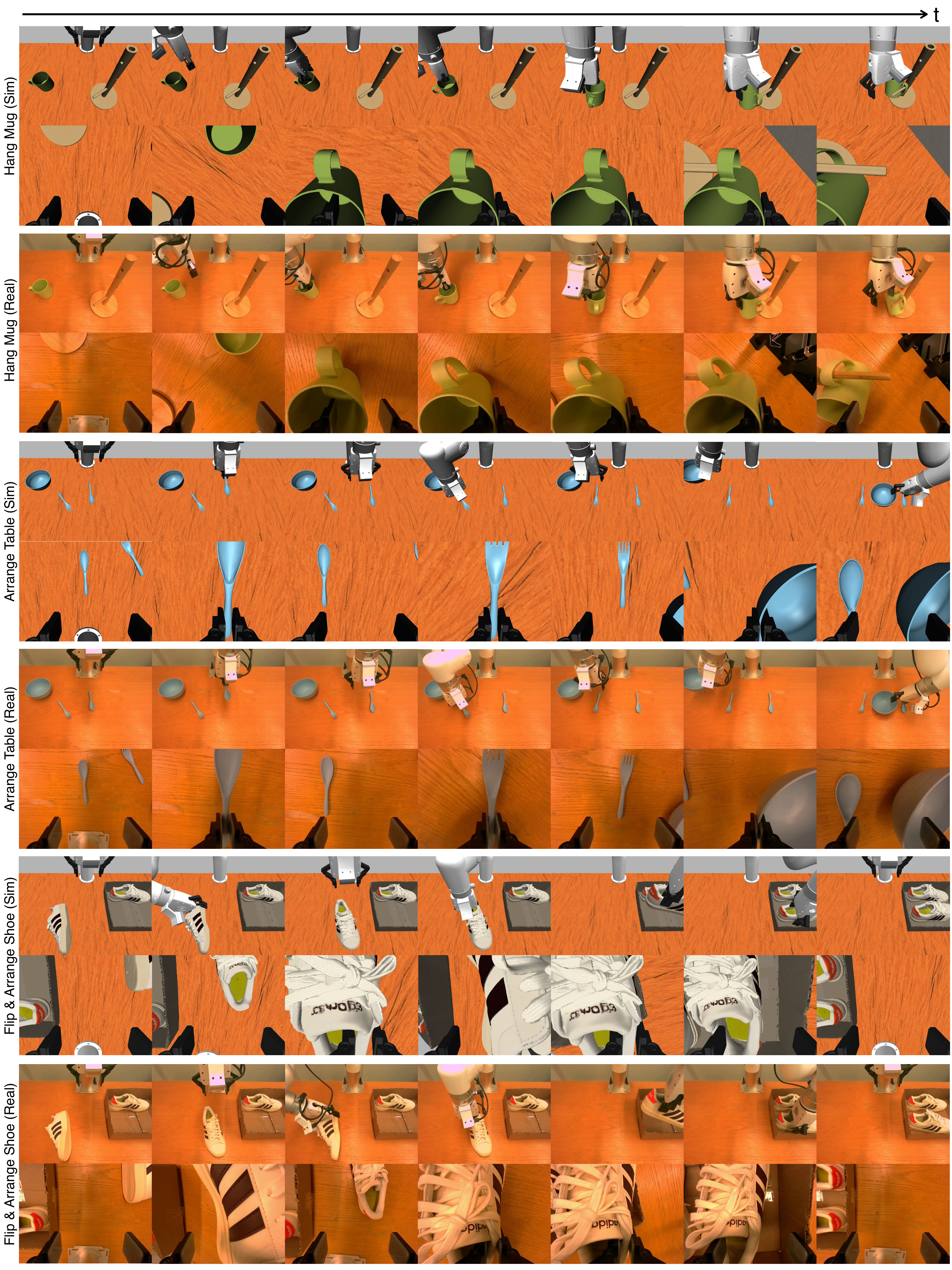}
    \caption{%
        \textbf{Sim-to-real rollout comparison.}
        Representative simulated and real-world executions
        of \textit{Hang Mug}, \textit{Arrange Table}, and
        \textit{Flip \& Arrange Shoe}, shown from top to bottom.
        For each task, the simulated sequence is followed
        by its real-world counterpart. Within each sequence,
        external-camera views appear above wrist-camera views.
        Time progresses from left to right, showing corresponding
        manipulation stages across sim and real.
    }
    \label{fig:sim2real_comparison}
\end{figure*}

We train policies in simulation with domain randomization
and evaluate them on the physical robot.
Figure~\ref{fig:sim2real_comparison} presents representative
simulation and real-world rollouts for all three tasks:
\textit{Hang Mug}, \textit{Arrange Table}, and
\textit{Flip \& Arrange Shoe}.
The paired sequences show corresponding manipulation stages
from both camera views, illustrating policy transfer despite
differences in lighting, object appearance, and rendering
between simulation and the real world.

\end{document}